%% file: main.tex
\documentclass{article}
\usepackage[T1]{fontenc}
\usepackage[expansion=false]{microtype} 
\ifdefined\pdfminorversion\pdfminorversion=7\relax\fi
\usepackage{graphicx}
\usepackage{booktabs}
\usepackage{array}
\usepackage[hyperfootnotes=false]{hyperref}
\usepackage{iftex}
\ifXeTeX
  \newcommand{\mostliteral}[1]{}
\else\ifLuaTeX
  \newcommand{\mostliteral}[1]{\pdfextension literal direct {#1}}
\else
  \newcommand{\mostliteral}[1]{\pdfliteral direct {#1}}
\fi\fi
\newcommand{\pdfgreek}[2]{\mostliteral{/Span << /ActualText <FEFF#1> >> BDC}#2\mostliteral{EMC}}

\usepackage[preprint]{icml2026}
\hypersetup{pdfsubject={Preprint}}
\usepackage{type1cm}
\usepackage{xurl}
\makeatletter
\newcommand{\setaffiliationorder}[1]{%
  \@for\affid:=#1\do{%
    \stepcounter{@affiliationcounter}%
    \newcounter{@affil\affid}%
    \setcounter{@affil\affid}{\value{@affiliationcounter}}%
  }%
}
\gdef\icmlcorrespondingauthor@text{ChuangWei~Liu and~Bo~Lu}
\makeatother
\usepackage{amsmath,amssymb,mathtools}
\usepackage{algorithm}
\usepackage{algorithmic}
\usepackage{xcolor}
\usepackage{placeins}
\input{most-tables}
\usepackage{multicol}
\newcolumntype{Z}{>{\centering\arraybackslash}m{.076\textwidth}}
\definecolor{oursteal}{HTML}{287B78}

\newcommand{\mat}[1]{\mathbf{#1}}
\newcommand{\mosttitle}[1]{%
    {\rmfamily\bfseries\itshape #1}%
}
\icmltitlerunning{MoSt-GS: Monocular Reconstruction of Motion and Internal Stress}

\begin{document}
\twocolumn[
\icmltitle{\texorpdfstring{\mosttitle{MoSt-GS}: Physics-Based Monocular Reconstruction of Motion\\and Internal Stress with Gaussian Splatting}{MoSt-GS: Physics-Based Monocular Reconstruction of Motion and Internal Stress with Gaussian Splatting}}
\setaffiliationorder{soochow,scanark,zhejiang,tongji}
\begin{icmlauthorlist}
\icmlauthor{Chao He}{soochow,scanark}
\icmlauthor{Bruce X.B. Yu}{zhejiang}
\icmlauthor{YuHao Guo}{soochow}
\icmlauthor{Yun Peng}{tongji,scanark}
\icmlauthor{ChuangWei Liu}{tongji,scanark}
\icmlauthor{Bo Lu}{soochow}
\end{icmlauthorlist}
\icmlaffiliation{soochow}{Soochow University}
\icmlaffiliation{zhejiang}{Zhejiang University}
\icmlaffiliation{tongji}{Tongji~\mbox{University}}
\icmlaffiliation{scanark}{ScanArk, Shanghai}
\icmlkeywords{Gaussian splatting, differentiable physics, monocular dynamic reconstruction, physical motion recovery, internal stress}
\vskip 0.3in
]
\printAffiliationsAndNotice{}
\setlength{\textfloatsep}{18pt plus 8pt minus 3pt}

\begin{abstract}
Recovering 3D motion, deformation, and internal stress from a single moving camera requires estimating the object's initial geometry. Without simultaneous multi-view constraints, hidden surfaces and object geometry remain uncertain. Although camera motion reveals additional surfaces, ongoing deformation makes their initial positions difficult to infer. Such geometric uncertainty can distort contact dynamics and internal stress. Our key insight is that dynamic deformation itself provides evidence about the initial geometry. We present \mbox{MoSt-GS}, which leverages differentiable physics to jointly refine initial geometry, velocity, and appearance from observations across time. We bind visual Gaussians to independently sampled volumetric material points in reference space and introduce adaptive resampling to accommodate geometric corrections. The same deformation gradients drive Gaussian transport and determine internal stress through the constitutive law without stress supervision. Experiments demonstrate that \mbox{MoSt-GS} achieves state-of-the-art performance in rendering quality, stress recovery, and geometric accuracy on our benchmark. Furthermore, the reconstructed objects can serve as physically interactive digital twins, supporting novel robotic interactions in Isaac~Sim without additional fitting.
\end{abstract}

\begin{figure}[!t]
\centering
\includegraphics[width=\columnwidth]{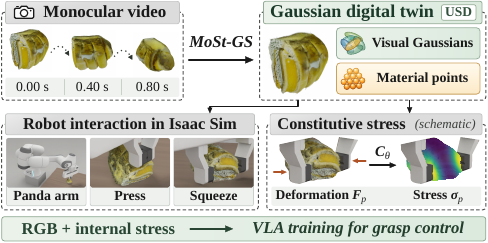}
\caption{\textbf{From monocular video to a digital twin.}
\mbox{MoSt-GS} exports a Gaussian USD asset that a gripper presses and squeezes in Isaac~Sim. The schematic shows how the constitutive law maps deformation to internal stress.}
\label{fig:teaser}
\end{figure}

\setlength{\parskip}{4pt plus 1.5pt minus .5pt}
\setlength{\dbltextfloatsep}{14pt plus 2pt minus 2pt}
\setlength{\abovedisplayskip}{6pt plus 3pt minus 3pt}
\setlength{\belowdisplayskip}{6pt plus 3pt minus 3pt}
\section{Introduction}
\label{sec:introduction}
Reconstructing deformable objects from real-world video offers a practical way to build interactive digital twins for robot learning \citep{jiang2025phystwin,yang2025physworld}. These twins must reproduce how objects look, move, and deform under load. As Figure~\ref{fig:teaser} illustrates, linking visible deformation to internal stress can help train vision--language--action (VLA) policies for gentle manipulation \citep{huang2023defgraspnets,ikemura2025gentle}.

For elastic objects, initial geometry and material distribution govern when contact begins and how loads propagate \citep{kaneko2025sfc}. The undeformed material domain also provides the reference for measuring local deformation, from which the constitutive law determines stress \citep{xie2024physgaussian}. Even with known material parameters, errors in the initial geometry and material domain can distort motion and substantially degrade both rendering quality and stress estimation accuracy.

Estimating this geometry is particularly difficult from monocular video. A single moving camera lowers capture costs and avoids camera synchronization, but each frame leaves object thickness and hidden surfaces poorly constrained. As the camera reveals new surfaces, the object deforms under load, complicating direct fusion of successive views. We therefore seek a single initial state whose dynamics explain these observations across different stages of deformation.

Dynamic Gaussian Splatting can fit these views with different combinations of motion and appearance, leaving material trajectories ambiguous \citep{yang2024deformable,wu2024fourdimensional}. Differentiable physics relates these trajectories to the initial state. PAC-NeRF \citep{li2023pacnerf} fixes the initial geometry during parameter estimation, while Lagrangian Particle Optimization (LPO) refines it through simulation \citep{kaneko2024lpo}. Both rely on synchronized multi-view observations.

MonoPhysics \citep{rho2026monophysics} jointly estimates geometry, initial velocity, and material parameters from a fixed monocular view. It does not combine the deformed geometry progressively revealed by a moving camera with contact responses to refine the initial material domain. Moreover, even with adaptive particle volumes, using Gaussians as material points ties mass sampling to visual detail.

We introduce \textbf{MoSt-GS}, an inverse physics framework that jointly recovers the 3D motion and internal stress of deformable objects from a single moving camera. Our key insight is that the very deformation that complicates monocular reconstruction also provides physical evidence for recovering the initial state. By coupling progressively revealed geometry with the observed dynamic response through inverse physics, we can jointly refine the initial material domain and the resulting motion.

To relate these observations to the undeformed object, we bind visual Gaussians to independently sampled volumetric material points in reference space. This lets Gaussian density follow visual detail without dictating how mass is sampled. As the initial geometry changes, drift in local sampling density or total volume triggers adaptive particle-based sampling (PBS). We resample the interior, recompute particle volumes and masses, and renew the bindings.

We simulate motion with the differentiable material point method (MPM) and render each frame from its observed viewpoint. RGB and silhouette losses update appearance and constrain the initial state along two paths. Through the bindings, errors on newly visible surfaces directly refine the initial material domain. Backpropagation through MPM uses the observed motion and contact response to refine both that domain and the initial velocity.

We then recompute the entire trajectory from the refined initial state. The deformation gradients that transport the Gaussians also determine internal stress through the constitutive law.

Our main contributions are as follows.
\begin{itemize}
\setlength{\itemsep}{1pt}\setlength{\parsep}{0pt}

\item We propose MoSt-GS, a differentiable physics framework for monocular dynamic reconstruction and internal stress recovery. By modeling contact dynamics, MoSt-GS jointly optimizes initial shape and velocity using newly revealed geometry across viewpoints and the temporal evolution of deformation.

\item We propose a joint visual and physical optimization strategy combining reference-space binding with adaptive material resampling. Independently sampled Gaussians and material points allow greater flexibility in optimizing surface geometry and texture separately from volumetric geometry while preserving deformation consistency, improving both visual fidelity and dynamic accuracy.

\item We propose a visually constrained stress recovery mechanism that exploits the sensitivity of contact dynamics to initial geometry. Visual refinement of the initial geometry enables stress recovery from simulated deformation gradients without stress supervision, further validating the physical consistency of the reconstructed visual and material geometries.

\end{itemize}

\begin{figure*}[t]
\centering
\includegraphics[width=\textwidth]{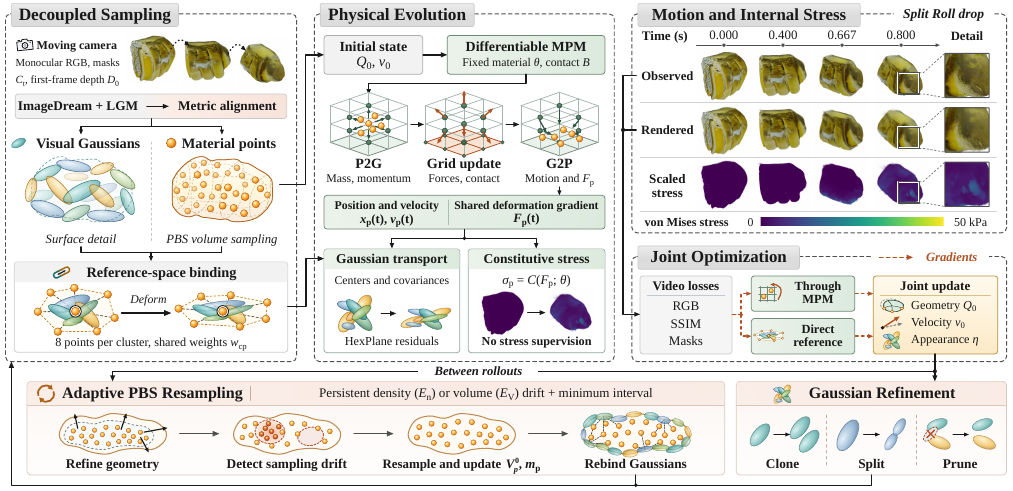}
\caption{\textbf{Overview of MoSt-GS.} Visual Gaussians and volumetric material points are sampled independently and bound in reference space. Differentiable MPM models contact dynamics and provides shared deformation gradients for Gaussian transport and constitutive stress recovery without stress supervision. Monocular video losses jointly optimize the initial geometry, initial velocity, and appearance. Between rollouts, Gaussian refinement adapts visual detail, while persistent deviations in sampling density or volume trigger adaptive PBS resampling and rebinding. }
\label{fig:overview}
\end{figure*}

\section{Related Work}
\label{sec:related}
\paragraph{Dynamic Gaussian reconstruction.} 3D Gaussian Splatting enables efficient scene reconstruction and novel-view synthesis through anisotropic Gaussian primitives \citep{kerbl2023gaussians}. Deformable 3D Gaussians and 4D-GS extend this representation to dynamic scenes by learning time-dependent Gaussian deformations \citep{yang2024deformable,wu2024fourdimensional}. Dynamic 3D Gaussians further exploit appearance persistence and local rigidity for dense motion tracking \citep{luiten2024dynamic}. Although these methods achieve high visual fidelity, their learned deformations are not explicitly governed by continuum mechanics, limiting their ability to recover physically consistent material motion and internal stress.

\paragraph{Physics-based Gaussian reconstruction.} PhysGaussian integrates MPM with Gaussian Splatting to simulate physically realistic dynamics \citep{xie2024physgaussian}. PhysDreamer further estimates material properties and initial velocities from generated videos \citep{zhang2024physdreamer}. ReconPhys binds Gaussians to a spring--mass system and predicts physical attributes while keeping its Gaussian predictor frozen \citep{wang2026reconphys}. MonoPhysics uses each Gaussian as both a rendering primitive and a material point \citep{rho2026monophysics}, tying physical discretization to visual sampling. MoSt-GS independently samples visual Gaussians and volumetric material points, combining reference-space binding with adaptive material resampling to accommodate distinct geometric requirements for rendering and simulation while preserving deformation consistency.

\paragraph{Inverse physics from video.} PAC-NeRF combines neural radiance fields with MPM for physical system identification from multi-view videos \citep{li2023pacnerf}. LPO further optimizes Lagrangian particle positions and features across time to correct initial geometry under sparse multi-view observations \citep{kaneko2024lpo}. GIC uses multi-view dynamic reconstruction to guide physical property identification \citep{cai2024gic}. NeuPhysics extends inverse physics to monocular videos by connecting neural geometry with differentiable simulation through a hexahedral mesh \citep{qiao2022neuphysics}. With a moving monocular camera, successive viewpoints reveal previously hidden surfaces at different stages of deformation. MoSt-GS exploits contact dynamics to relate these observations to the initial material domain, enabling newly revealed geometry and temporal deformation to jointly constrain the initial shape and velocity.

\paragraph{Internal stress recovery.} Recovering internal mechanical states from visual observations requires relating surface motion to volumetric deformation. MORPH-DSLAM estimates internal strain and stress from monocular observations given known geometry and material properties \citep{badias2022morph}. Learned simulators and neural constitutive models further enable data-driven modeling of material dynamics \citep{sanchezgonzalez2020learning,ma2023nclaw}. PIDG predicts velocity and stress fields under optical flow supervision and momentum constraints \citep{hong2026pidg}. MoSt-GS explicitly accounts for the dependence of contact dynamics on uncertain initial geometry. By refining the initial material domain through visual observations, we derive internal stress from the resulting deformation gradients through a prescribed constitutive law without stress supervision.

\section{Motion and Stress Recovery}
\label{sec:problem}
\paragraph{Problem setting.}
We recover the 3D motion and internal stress of a deformable object from a monocular RGB video $\{I_t\}_{t=0}^{T}$ with foreground masks $M_t$. Camera intrinsics and poses $C_t$ can be estimated from static background features using COLMAP~\citep{schoenberger2016sfm}. First-frame depth $D_0$ sets the physical scale and can be estimated using a metric depth variant of Depth Anything V2~\citep{yang2024depthanythingv2}.

\paragraph{Initial state.}
At release, material points \mbox{$Q_0=\{q_p\}_{p=1}^{N}$} and visual Gaussians $G_0$ represent the undeformed body $\Omega_0$. We jointly optimize $Q_0$, a uniform initial velocity $v_0$, and visual parameters $\pdfgreek{03B7}{\eta}$ to explain the video with a single physical trajectory.

Given gravity and contact conditions $\mathcal B$ and fixed material parameters $\pdfgreek{03B8}{\theta}$, the simulator $\Phi_t$ advances the initial state $S_0$ to
\begin{equation}
S_t=\Phi_t\bigl(S_0(Q_0,v_0);\pdfgreek{03B8}{\theta},\mathcal B\bigr).
\label{eq:state}
\end{equation}
Here $\pdfgreek{03B8}{\theta}$ includes Young's modulus $E$, Poisson's ratio $\pdfgreek{03BD}{\nu}$, and density $\pdfgreek{03C1}{\rho}$. Each point $p$ has position $x_p(t)$, velocity $v_p(t)$, and deformation gradient $F_p(t)$ in $S_t$. We initialize \mbox{$F_p(0)=\mat I$} for a stress-free reference state.

We transport $G_0$ with the material via $\mathcal W$ and render from $C_t$ via $\mathcal R$,
\begin{equation}
\widehat I_t=\mathcal R\bigl(\mathcal W(G_0,Q_0,S_t),C_t\bigr).
\label{eq:observation}
\end{equation}
The same deformation gradients yield the constitutive stress $\sigma_p(t)=\mathcal C(F_p(t);\pdfgreek{03B8}{\theta})$ without stress supervision. A change in initial thickness, for example, can shift contact onset and thus alter both visible deformation and internal stress.

\section{Differentiable Reconstruction}
\label{sec:method}
A moving camera reveals new surfaces as the object deforms. MoSt-GS uses differentiable contact dynamics to trace these surfaces back to their initial positions and jointly refine the initial shape and velocity (Figure~\ref{fig:overview}).

\subsection{Binding Appearance to Material Points}
\label{sec:reference}
\paragraph{Initial body.}
We align the Gaussian prior from ImageDream and LGM~\citep{wang2023imagedream,tang2024lgm} to the first-frame mask $M_0$ and depth $D_0$. We voxelize Gaussian opacity and fill enclosed regions. PBS uses the resulting signed distance field to relax interior samples independently of local Gaussian density. For estimated volume $\widehat V_0$, each of the $N$ interior points receives volume $V_p^0=\widehat V_0/N$ and mass $m_p=\pdfgreek{03C1}{\rho}V_p^0$.

\paragraph{Reference coordinates.}
Let $\bar q_p$ be the PBS sample at the start of a stage and $q_p$ its optimized reference position. We bind Gaussian $g$ to its nearest anchor $c(g)$ and the anchor's seven nearest neighbors, forming $\mathcal N(c(g))$. The cluster's normalized inverse-square distance weights $w_{c(g)p}$ remain fixed within the stage. The reference center $X_g$ combines a trainable visual coordinate $u_g$ with weighted position corrections,
\begin{equation}
X_g=u_g+\sum_{p\in\mathcal N(c(g))}w_{c(g)p}(q_p-\bar q_p).
\label{eq:reference}
\end{equation}
Updating $q_p$ moves both the material point and nearby Gaussian centers. Updating $u_g$ refines visual detail without redistributing mass.

\subsection{Material Motion, Gaussian Transport, and Stress}
\label{sec:transport}
We use the differentiable material point method (MPM) in Genesis~\citep{genesis2024} to integrate the momentum equation
\begin{equation}
\pdfgreek{03C1}{\rho}\frac{D\mat v}{Dt}=\nabla\!\cdot\boldsymbol{\sigma}+\pdfgreek{03C1}{\rho}\mat g.
\label{eq:momentum}
\end{equation}
Here $\mat v$, $\mat g$, and $\boldsymbol{\sigma}$ denote velocity, gravitational acceleration, and Cauchy stress. Points transfer mass and momentum to the grid, where internal forces, gravity, and contact under $\mathcal B$ update velocities. Interpolating grid velocities and their gradients back to the points advances $x_p$, $v_p$, and $F_p$.

\paragraph{Gaussian transport.}
We blend local affine maps induced by $F_p(t)$ to transport each Gaussian's center $X_g$ and covariance $\Sigma_g^0$,
\begin{align}
x_g(t)&=\sum_p w_{c(g)p}\bigl[x_p(t)+F_p(t)(X_g-q_p)\bigr],\label{eq:transport}\\
A_g(t)&=\sum_p w_{c(g)p}F_p(t),\nonumber\\
\Sigma_g^{\mathrm{base}}(t)&=A_g(t)\Sigma_g^0 A_g(t)^\top.\label{eq:covariance}
\end{align}
The sums span $\mathcal N(c(g))$. At release, $x_p(0)=q_p$ and \mbox{$F_p(0)=\mat I$} imply $x_g(0)=X_g$.

\paragraph{Constitutive stress.}
Evaluating stress per point preserves variation within each cluster. Write $F=F_p(t)=RU$ with rotation $R$, stretch $U$, and $J=\det F$. With Lam\'e coefficients $\mu=E/[2(1+\pdfgreek{03BD}{\nu})]$ and $\lambda=E\pdfgreek{03BD}{\nu}/[(1+\pdfgreek{03BD}{\nu})(1-2\pdfgreek{03BD}{\nu})]$, the fixed-corotated energy density is
\begin{equation}
\psi(F)=\mu\|F-R\|_F^2+\frac{\lambda}{2}(J-1)^2.
\label{eq:energy}
\end{equation}
Differentiating Eq.~\eqref{eq:energy} and converting to Cauchy stress gives
\begin{equation}
\sigma(F)=\frac{2\mu}{J}(F-R)F^\top+\lambda(J-1)\mat I.
\label{eq:stress}
\end{equation}
The von Mises stress at point $p$ is
\begin{equation}
s_p=\sqrt{\tfrac32\operatorname{dev}(\sigma_p):\operatorname{dev}(\sigma_p)}.
\label{eq:vm}
\end{equation}
Here $\operatorname{dev}$ extracts the deviatoric part and the colon denotes the tensor inner product. Rigid rotation can change the image but induces no stress since $F=R$ and $J=1$.

\subsection{Refining Visual Attributes}
\label{sec:hexplane}
We refine appearance with HexPlane \citep{cao2023hexplane} while Eq.~\eqref{eq:transport} determines each center. Querying the field at $X_g$ ties the correction to the same material region across views. At time $\tau_t$ in seconds, the field with plane and decoder weights $\pdfgreek{03C6}{\phi}$ predicts log-scale, rotation, opacity logit, and RGB residuals,
\begin{equation}
(\delta s_g,\delta r_g,\delta o_g,\delta c_g)
 =H_{\pdfgreek{03C6}{\phi}}(X_g,\tau_t).
\label{eq:hexplane}
\end{equation}
We normalize spatial coordinates by scene length and a fixed bound, and time by a fixed temporal scale. We bilinearly sample the six planes $xy$, $xz$, $yz$, $xt$, $yt$, and $zt$. Four channels per plane and four normalized coordinates feed a $28\!\rightarrow\!64\!\rightarrow\!10$ MLP with SiLU activation. Its output layer starts at zero. We scale each output $a$ by applying $b_+\tanh(a)$ for $a\ge0$ and $b_-\tanh(a)$ otherwise, with positive bounds $b_\pm$. We bound quaternion-vector components by $\pm0.25$ and color residuals by $\pm0.15$. For scale and opacity, the expanded ranges $[-\log 2,0.12]$ and $[-4,1]$ allow thin structures to shrink or fade near the silhouette.

Let $S_g^\delta=\operatorname{diag}(\exp\delta s_g)$ and let $R_g^\delta$ be the rotation of the normalized quaternion $(1,\delta r_g)$. For base opacity $\alpha_g^0$ and spherical-harmonic color $c_g^{\rm SH}$, we render
\begin{align}
B_g(t)&=R_g^\delta(t)A_g(t)S_g^\delta(t),\nonumber\\
\Sigma_g(t)&=B_g(t)\Sigma_g^0B_g(t)^\top,\label{eq:visualcov}\\
\alpha_g(t)&=\operatorname{sigmoid}\bigl(\operatorname{logit}\alpha_g^0
                         +\delta o_g(t)\bigr),\nonumber\\
c_g(t)&=\operatorname{clamp}\bigl(c_g^{\mathrm{SH}}+\delta c_g(t),0,1\bigr).
\label{eq:visualattributes}
\end{align}
These residuals affect rendering only. Stress depends on the MPM deformation gradients $F_p(t)$.

\subsection{Learning the Initial State from Video}
\label{sec:optimization}
The visual parameters $\pdfgreek{03B7}{\eta}$ comprise $u_g$, base covariances, spherical harmonic coefficients, opacities, and field weights $\pdfgreek{03C6}{\phi}$. We jointly optimize $Q_0$, $v_0$, and $\pdfgreek{03B7}{\eta}$ over sampled frames $\mathcal T$ by minimizing
\begin{equation}
\begin{aligned}
\mathcal L(Q_0,v_0,\pdfgreek{03B7}{\eta})
 &=\frac{1}{|\mathcal T|}\sum_{t\in\mathcal T}\ell_t
   +\lambda_D\mathcal L_D+\mathcal L_{\rm ref},\\
\ell_t&=\lambda_I\mathcal L_I(\widehat I_t,I_t)
       +\lambda_M\mathcal L_M(\widehat M_t,M_t)\\
 &\quad+\lambda_S\mathcal L_{\rm SSIM}(\widehat I_t,I_t).
\end{aligned}
\label{eq:objective}
\end{equation}
Each frame contributes an RGB $L_1$ loss, binary cross-entropy for the rendered mask $\widehat M_t$, and \mbox{$1-\mathrm{SSIM}$}. $\mathcal L_D$ compares rendered depth $\widehat D_0$ with $D_0$ on visible pixels. $\mathcal L_{\rm ref}$ anchors points to their stage samples, smooths position corrections, and includes surface penalties where applicable.

\paragraph{Image gradients.}
Each update simulates motion from release through the last sampled frame. With fixed bindings, two gradient paths connect $\ell_t$ to $Q_0$,
\begin{equation}
\frac{d\ell_t}{dQ_0}
=\underbrace{\frac{\partial\ell_t}{\partial S_t}\frac{\partial\Phi_t}{\partial Q_0}}_{\text{through dynamics}}
+\underbrace{\left.\frac{\partial\ell_t}{\partial Q_0}\right|_{S_t}}_{\text{direct reference}}.
\label{eq:evidence}
\end{equation}
The first term propagates image errors through MPM, allowing rebound timing to constrain the initial contact surface. The second differentiates the reference centers and offsets in Eqs.~\eqref{eq:reference} and~\eqref{eq:transport} at fixed $S_t$. Both refine $Q_0$. MPM gradients also update $v_0$, and rendering gradients update $\pdfgreek{03B7}{\eta}$.

The first frame constrains visible geometry at release. Contact timing and extent constrain the initial positions of surfaces revealed later. After each Adam update across sampled frames, we recompute deformation and stress from the revised initial state.

\subsection{Adaptive Visual and Material Sampling}
\label{sec:adaptive}\label{ext:sec:adaptive}\label{sec:surf}
We independently adapt the sampling of visual Gaussians and volumetric material points to accommodate evolving visual detail and material geometry. Accumulated image-space gradients guide Gaussian cloning and splitting, while redundant Gaussians are pruned according to the renderer's refinement rule. Newly generated Gaussians are bound to reference clusters. Material point identities, reference volumes, and masses remain fixed within each rollout.

\captionsetup[figure]{skip=4pt}
\setlength{\dbltextfloatsep}{8pt plus 2pt minus 2pt}
\setlength{\textfloatsep}{8pt plus 2pt minus 2pt}
\setlength{\intextsep}{5pt plus 2pt minus 1pt}
\setlength{\floatsep}{5pt plus 1pt minus 1pt}
\begin{table*}[!t]
\caption{\textbf{Four bread impacts.} Depth is foreground RMSE. Stress metrics are Pearson $r$ and scale-aligned relative $L_2$ error (Amp.).}
\label{tab:main_comparison}
\label{tab:main_comparison_a}
\label{tab:main_comparison_b}
\label{tab:bread}
\centering\small
\MSgrid{8.75}{9.75}{2.2}
\begin{tabular}{L{.142}*{2}{C{.085}C{.078}C{.085}C{.101}C{.080}}}
\toprule
\raisebox{-10pt}[0pt][0pt]{\textbf{Method}} & \multicolumn{5}{c}{\textbf{Fan Loaf\enspace$\cdot$\enspace side throw}} & \multicolumn{5}{c}{\textbf{Split Roll\enspace$\cdot$\enspace vertical drop}}\\
\cmidrule(lr){2-6}\cmidrule(lr){7-11}
 & \shortstack{PSNR\,$\uparrow$\\(dB)} & \shortstack{IoU\,$\uparrow$\\(\%)} & \shortstack{Depth\,$\downarrow$\\(cm)} & \shortstack{Stress\vphantom{$\uparrow$}\\\vphantom{(}$r$\,$\uparrow$} & \shortstack{Amp.\,$\downarrow$\\(\%)} & \shortstack{PSNR\,$\uparrow$\\(dB)} & \shortstack{IoU\,$\uparrow$\\(\%)} & \shortstack{Depth\,$\downarrow$\\(cm)} & \shortstack{Stress\vphantom{$\uparrow$}\\\vphantom{(}$r$\,$\uparrow$} & \shortstack{Amp.\,$\downarrow$\\(\%)} \\
\midrule
Deformable-GS & \textbf{30.74} & \phantom{0}3.29 & 0.635 & -- & -- & 16.05 & \phantom{0}8.14 & 1.326 & -- & --\\
4D-GS & 29.06 & \phantom{0}2.42 & 0.719 & -- & -- & 16.11 & \phantom{0}7.98 & 1.377 & -- & --\\
ReconPhys & 18.08 & 66.37 & 6.065 & -- & -- & 17.49 & 78.20 & 2.823 & -- & --\\
PIDG & 30.39 & 18.17 & 0.600 & $-$0.6815 & 92.58 & 16.06 & \phantom{0}9.08 & 1.207 & $-$0.7295 & 89.44\\
MonoPhysics & 20.74 & 75.23 & 3.467 & \phantom{$-$}0.5194 & 89.87 & 20.45 & 84.48 & 1.131 & \phantom{$-$}0.8663 & 45.34\\
\MSband{MSblue}\textbf{MoSt-GS} & 29.31 & \textbf{98.71} & \textbf{0.140} & \phantom{$-$}\textbf{0.8922} & \textbf{41.85} & \textbf{28.45} & \textbf{98.83} & \textbf{0.128} & \phantom{$-$}\textbf{0.9979} & \phantom{0}\textbf{5.90}\\
\specialrule{.55pt}{.9pt}{0pt}
\end{tabular}
\par\nointerlineskip
\MSgrid{8.75}{9.75}{2.2}
\begin{tabular}{L{.142}*{2}{C{.085}C{.078}C{.085}C{.101}C{.080}}}
\addlinespace[1.6pt]
\raisebox{-10pt}[0pt][0pt]{\textbf{Method}} & \multicolumn{5}{c}{\textbf{Box Loaf\enspace$\cdot$\enspace tilted drop}} & \multicolumn{5}{c}{\textbf{Box Loaf\enspace$\cdot$\enspace side throw}}\\
\cmidrule(lr){2-6}\cmidrule(lr){7-11}
 & \shortstack{PSNR\,$\uparrow$\\(dB)} & \shortstack{IoU\,$\uparrow$\\(\%)} & \shortstack{Depth\,$\downarrow$\\(cm)} & \shortstack{Stress\vphantom{$\uparrow$}\\\vphantom{(}$r$\,$\uparrow$} & \shortstack{Amp.\,$\downarrow$\\(\%)} & \shortstack{PSNR\,$\uparrow$\\(dB)} & \shortstack{IoU\,$\uparrow$\\(\%)} & \shortstack{Depth\,$\downarrow$\\(cm)} & \shortstack{Stress\vphantom{$\uparrow$}\\\vphantom{(}$r$\,$\uparrow$} & \shortstack{Amp.\,$\downarrow$\\(\%)} \\
\midrule
Deformable-GS & 13.76 & \phantom{0}6.32 & 1.477 & -- & -- & 15.08 & \phantom{0}7.24 & 1.222 & -- & --\\
4D-GS & 13.79 & \phantom{0}6.21 & 1.525 & -- & -- & 15.05 & \phantom{0}7.24 & 1.325 & -- & --\\
ReconPhys & 12.00 & 53.30 & 5.418 & -- & -- & 15.49 & 64.74 & 4.189 & -- & --\\
PIDG & 13.76 & \phantom{0}8.92 & 1.426 & $-$0.7590 & 85.34 & 15.07 & 10.58 & 1.056 & $-$0.1048 & 91.98\\
MonoPhysics & 21.69 & 92.21 & 0.662 & \phantom{$-$}0.8169 & 50.37 & 22.15 & 90.38 & 0.763 & \phantom{$-$}0.7391 & 62.38\\
\MSband{MSblue}\textbf{MoSt-GS} & \textbf{25.35} & \textbf{97.51} & \textbf{0.186} & \phantom{$-$}\textbf{0.9840} & \textbf{15.80} & \textbf{27.63} & \textbf{98.72} & \textbf{0.131} & \phantom{$-$}\textbf{0.8810} & \textbf{43.55}\\
\bottomrule
\end{tabular}
\end{table*}

\paragraph{Adaptive material resampling.}
As the initial geometry evolves during optimization, the material discretization may become inconsistent with the updated material domain. We therefore monitor both local density variations and global volume discrepancies to adaptively trigger PBS resampling. Let $n_i(Q)$ denote the PBS kernel sum around point $i$ in configuration $Q$, including $i$ once. Relative to the stage sample $\bar Q=\{\bar q_p\}$, we compute the 90th percentile of absolute relative density changes,
\[
E_n=P_{90,i}\left(\left|\frac{n_i(Q_0)}{n_i(\bar Q)}-1\right|\right).
\]
Local density variations can occur without changes in total volume, while boundary evolution can alter the occupied volume with limited local distortion. We therefore complement the density criterion with the discrepancy between the occupied volume $V_{\rm domain}$ and the total reference volume $V_{\rm disc}=\sum_p V_p^0$,
\[
E_V=\frac{|V_{\rm domain}-V_{\rm disc}|}
           {\max(V_{\rm domain},V_{\rm disc})}.
\]
We evaluate $E_n$ every 20 updates and $E_V$ every 80. Two consecutive evaluations with $E_n>0.20$ or two with $E_V>0.10$ trigger resampling. Both counters are reset at each stage. Resampling is deferred until the 50-update global warm-up ends and the current stage has completed at least 80 updates.

\paragraph{State transfer.}
Upon triggering resampling, we reconstruct the material domain from the optimized Gaussian reference centers $X_g$, base covariances, and opacities. After 200 PBS relaxation iterations, we recompute particle volumes and masses and rebind the Gaussians. Setting $Q'_0=\bar Q'$ and $u'_g=X_g$ preserves the Gaussian reference centers during rebinding. We retain the optimized initial velocity and appearance parameters while resetting Adam moments for the new material positions. Each rollout starts with identity deformation gradients and zero affine velocity gradients. Gradients propagate only within each optimization stage.

This strategy allows the material discretization to adapt to the evolving geometry independently of visual sampling density, while maintaining deformation consistency between the two representations.

\begin{figure*}[t]
\centering
\includegraphics[width=0.9\textwidth]{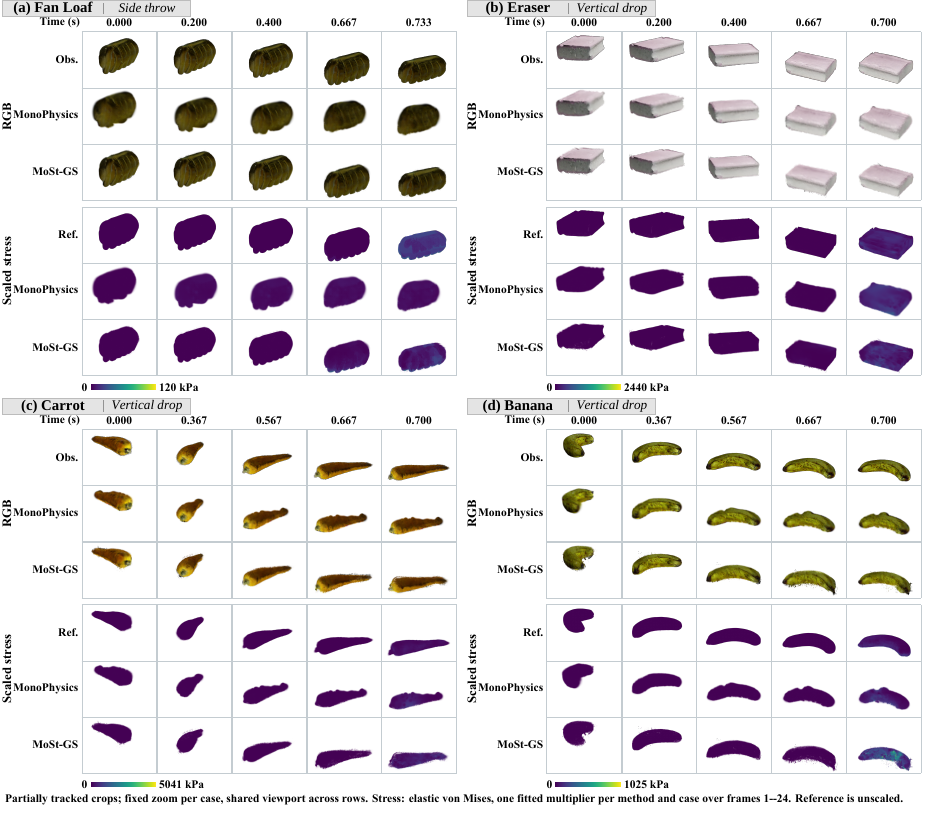}
\caption{\textbf{Motion and von Mises stress.} Each prediction uses one scale factor per sequence. The FEM reference is unscaled.}
\label{fig:reconstruction}
\end{figure*}
If a later view reveals a thicker underside, PBS can redistribute points there, changing the next simulated impact without changing the Gaussian count.

\setlength{\parskip}{2pt plus 1pt minus .5pt}
\section{Experiments}
\label{sec:experiments}\label{sec:bread}
\subsection{Experimental Setup}
We simulate seven impacts in NVIDIA Isaac Sim using OmniObject3D assets \citep{wu2023omniobject3d} to obtain initial velocities and internal stresses that are difficult to measure together in practice. To test recovery across discretizations, we use the finite element method (FEM) in PhysX for ground truth and MPM in Genesis for reconstruction.

Each sequence contains 25 RGB frames and masks from one calibrated moving camera, with metric depth only at release. All methods share the same LGM prior. We hold material parameters fixed in the main experiments.

Stress magnitudes vary with the solver and even its time step. For MoSt-GS, MonoPhysics, and PIDG, we fit one nonnegative scale per method and sequence to the FEM curve at evaluation. This lets us compare loading profiles while preserving peak timing.

\raggedbottom
\setlength{\parskip}{2.9pt plus 1pt minus .5pt}
\subsection{Comparisons with Existing Methods}
\phantomsection\label{sec:visualresults}
\textbf{Appearance and geometry.}
MoSt-GS ranks first in silhouette IoU and depth accuracy on all four bread impacts (Table~\ref{tab:main_comparison}). With the same prior as MonoPhysics, we gain 6.43\,dB in mean foreground PSNR, raise IoU from 85.57\% to 98.44\%, and lower depth RMSE from 1.506 to 0.146\,cm.

On Fan Loaf, Deformable-GS and 4D-GS exceed 29\,dB but reach only 3.29\% and 2.42\% IoU, with depth errors of 0.635 and 0.719\,cm. The first view poorly constrains the underside. Both methods fit later views without using contact dynamics to correct its initial shape, so large errors in the prior can persist in silhouette and depth. ReconPhys reaches 66.37\% IoU but leaves gaps in coverage.

MoSt-GS captures overall object shape and fine folds along the edges of Fan Loaf (Figure~\ref{fig:reconstruction}). MonoPhysics produces incomplete, uneven contours that fail to track the observed deformation. Although MonoPhysics adapts particle volumes, using Gaussians as material points ties mass sampling to visual detail. We concentrate Gaussians along folds and sample the interior independently. We render each deformed state from the camera pose at that instant and iteratively backpropagate RGB and silhouette errors through MPM to refine the initial geometry and motion.

\paragraph{Motion and internal stress.}\phantomsection\label{sec:stressresults}
MoSt-GS leads both stress metrics on all four impacts (Table~\ref{tab:main_comparison}). Relative to \mbox{MonoPhysics}, mean stress correlation rises from 0.735 to 0.939 and aligned error falls from 61.99\% to 26.77\%. PIDG yields negative correlations in all four cases. Its flow constraints cannot distinguish internal strains that produce the same image motion.

\begin{figure}[t]
\centering
\includegraphics[width=\columnwidth]{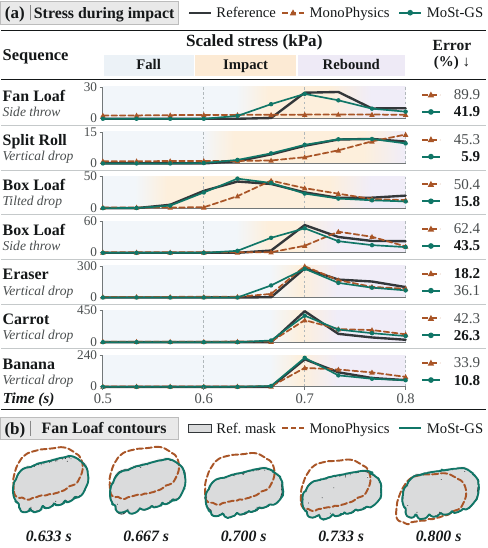}
\caption{\textbf{Impact response.} (a) Scaled mean von Mises stress during fall, impact, and rebound. Shading indicates the approximate motion phases. Relative $L_2$ errors are computed over frames 1--24. (b) MoSt-GS accurately captures the evolving folds at the base of Fan Loaf.}
\label{fig:impact_detail}
\end{figure}

On Fan Loaf, MoSt-GS raises mean silhouette IoU from 75.23\% to 98.71\% and reduces aligned stress error from 89.87\% to 41.85\% relative to MonoPhysics (Table~\ref{tab:main_comparison}). Figure~\ref{fig:impact_detail}(b) shows where the silhouettes differ. From 0.633 to 0.733\,s, the lower contour predicted by MonoPhysics lies consistently above the reference boundary. MoSt-GS tracks both the overall outline and the individual folds along the lower edge as the loaf deforms.

The corresponding stress curves in Figure~\ref{fig:impact_detail}(a) show that MonoPhysics misses the sharp peak at impact. MoSt-GS predicts this peak one frame early and matches the peak frame on all six other sequences. On Split Roll, we capture the onset of unloading while MonoPhysics still predicts rising stress. The aligned error drops from 45.34\% to 5.90\%.

The lower contour reveals how deformation can help recover the initial material domain. Once free flight constrains velocity, the timing and extent of compression help locate the hidden underside at release. We backpropagate silhouette errors from successive views through MPM to refine this surface. Reference-space binding carries these corrections to the visual Gaussians, while adaptive PBS updates the independently sampled material points and their volumes. The same deformation gradients drive the contour motion in Figure~\ref{fig:impact_detail}(b) and yield the stress in Figure~\ref{fig:impact_detail}(a) through the constitutive law, without stress labels.
\begin{table}[!htb]
\centering\small
\caption{\textbf{Geometry refinement and adaptive PBS.} Means over four impacts. Stress is unscaled relative $L_2$ error.}
\label{tab:fullfit_geometry}
\MSgrid{8.45}{9.7}{1.2}
\begin{tabular}{C{.170}C{.175}C{.185}C{.146}C{.152}C{.172}}
\toprule
\bfseries\shortstack{Adaptive\\PBS\vphantom{$Q_0$}} & \bfseries\shortstack{Optimize\\$Q_0$} & \bfseries\shortstack{FG PSNR\\(dB) $\uparrow$} & \bfseries\shortstack{IoU\\(\%) $\uparrow$} & \bfseries\shortstack{Depth\\(cm) $\downarrow$} & \bfseries\shortstack{Stress\\(\%) $\downarrow$}\\\midrule
Off & Off & 26.97 & 97.25 & 0.153 & 52.19\\
Off & On  & 27.65 & 98.34 & 0.160 & 32.21\\

On & Off  & 27.12 & 97.52 & 0.161 & 47.04\\
\MSband{MSblue}\textbf{On}& \textbf{On} & \textbf{27.69} & \textbf{98.44} & \textbf{0.146} & \textbf{29.26}\\\bottomrule
\end{tabular}
\end{table}
\subsection{Ablation Studies}
\phantomsection\label{sec:controlled}
\textbf{Initial geometry.}
To isolate the contributions of geometry refinement and adaptive PBS to the results in Figure~\ref{fig:impact_detail}, we vary them independently across the four bread impacts (Table~\ref{tab:fullfit_geometry}). All fits use the same prior and 1000 updates. Without resampling, fitting velocity and appearance alone yields 97.25\% IoU. Refining $Q_0$ adds just 1.09 percentage points but cuts unscaled stress error by 38.3\%, from 52.19\% to 32.21\%. Because strain is measured relative to the initial shape, refining it improves stress recovery even when silhouettes already agree.

\textbf{Adaptive PBS.}
When density or volume drifts, PBS renews material points and their integration weights. Stress error falls from 52.19\% to 47.04\% with $Q_0$ fixed between renewals and from 32.21\% to 29.26\% with $Q_0$ optimized. PBS thus complements geometry refinement by updating the volume each point represents.

\begin{table}[!htb]
\caption{\textbf{Velocity fitting with fixed or refined shape.} Errors are in cm except for velocity (m/s).}
\label{tab:geometry}
\centering\small
\MSgrid{8.75}{10.15}{2.3}
\begin{tabular}{L{.550}C{.225}C{.225}}
\toprule
\MSth{Metric $\downarrow$} & \MSth{Fixed} & \MSth{Joint}\\
\midrule
Reference position RMSE & 16.430 & \textbf{0.643}\\
Reference center error & 15.621 & \textbf{0.637}\\
Centered shape RMSE & 5.095 & \textbf{0.085}\\
Trajectory position RMSE & 9.756 & \textbf{0.335}\\
Initial velocity error & 0.08783 & \textbf{0.00451}\\
\bottomrule
\end{tabular}
\end{table}
\textbf{Geometry and motion.}
Can fitting the release velocity compensate for an incorrect initial shape? In a controlled fall (Table~\ref{tab:geometry}), we compare velocity fitting alone with joint geometry and velocity optimization, holding appearance, mass, and volume fixed. Joint fitting reduces trajectory RMSE from 9.756 to 0.335\,cm and initial velocity error from 0.08783 to 0.00451\,m/s.\par
To isolate shape correction from translation, we center both bodies before comparing them. The remaining shape RMSE drops from 5.095 to 0.085\,cm. This confirms that observed motion constrains the shape at release and that recovering this shape improves the motion estimate in turn.
\setlength{\dbltextfloatsep}{8pt plus 1pt minus 1pt}

\setlength{\parskip}{2.9pt plus 1pt minus .5pt}
\begin{table}[!htb]
\centering\footnotesize
\caption{\textbf{Coupled vs.\ decoupled sampling.} Foreground PSNR (dB), 3D IoU (\%), and stress correlation with PBS renewal off.}
\label{tab:sampling_ablation}
\MSgrid{8.05}{9.65}{1.45}
\begin{tabular}{L{.225}L{.187}C{.216}C{.180}C{.192}}
\toprule
\MSth{Sequence} & \MSth{Sampling} & \MSth{FG PSNR\,$\uparrow$} & \MSth{3D IoU\,$\uparrow$} & \MSth{Stress $r$\,$\uparrow$}\\\midrule
Split Roll & Coupled   & 26.38 & 38.22 & 0.9904\\
           & Decoupled & \textbf{26.42} & \textbf{40.37} & \textbf{0.9948}\\
\MSdivider
Box Loaf (tilt) & Coupled   & 22.90 & 6.05 & 0.9667\\
                & Decoupled & \textbf{22.98} & \textbf{8.36} & \textbf{0.9841}\\\bottomrule
\end{tabular}
\end{table}

\paragraph{Independent sampling.}
We complement the projected contours in Figure~\ref{fig:impact_detail}(b) with a controlled test of the initial material domain in 3D (Table~\ref{tab:sampling_ablation}). We compare shared and independent positions for Gaussians and material points with matched sample counts and resampling disabled. Decoupling raises 3D IoU by 2.15 percentage points on Split Roll and 2.31 on the tilted Box Loaf. Stress correlation and foreground PSNR also improve on both sequences, validating independent sampling for both physical reconstruction and rendering.

\par\subsection{Practical Extensions}
\textbf{Estimated elasticity.}
We match short simulations to the Split Roll video to estimate \mbox{$(E,\pdfgreek{03BD}{\nu})=(31.62\,\mathrm{kPa},0.25)$}, then restart from the same prior with these values fixed. With these estimates, MoSt-GS outperforms MonoPhysics on all four metrics even when the baseline uses ground-truth elasticity (\mbox{Table~\ref{tab:estimatedelasticity}}). Foreground PSNR rises from 20.45 to 28.33\,dB and unscaled stress error falls from 70.26\% to 20.03\%. This demonstrates robustness to errors in elastic parameters and supports practical use when exact measurements are unavailable.
\begin{table}[!htb]
\centering\small
\caption{\textbf{Given vs.\ estimated elasticity on Split Roll.} PSNR (dB), IoU (\%), depth RMSE (cm), and unscaled stress error (\%).}
\label{tab:estimatedelasticity}
\MSgrid{8.4}{9.8}{1.15}
\begin{tabular}{L{.210}C{.182}C{.155}C{.130}C{.158}C{.165}}
\toprule
\MSth{Method} & \MSth{$(E,\pdfgreek{03BD}{\nu})$} & \MSth{PSNR\,$\uparrow$} & \MSth{IoU\,$\uparrow$} & \MSth{Depth\,$\downarrow$} & \MSth{Stress\,$\downarrow$}\\\midrule
MonoPhysics & Given & 20.45 & 84.48 & 1.131 & 70.26\\
\MSband{MSblue}MoSt-GS & Given & \textbf{28.45} & \textbf{98.83} & \textbf{0.128} & \textbf{12.24}\\
\MSband{MSviolet}MoSt-GS & Estimated & 28.33 & 98.75 & 0.141 & 20.03\\\bottomrule
\end{tabular}
\end{table}

\par\textbf{Asset reuse.}
We reconstruct the Split Roll from a single drop with differentiable MPM in Genesis and load the resulting USD asset directly into Isaac Sim (Figure~\ref{fig:robotasset}).
We retain MPM for interaction, using Newton MPM to simulate the bread's deformation and drive its bound Gaussians without refitting.
\par\noindent\begin{minipage}{\columnwidth}
\centering
\includegraphics[width=\linewidth]{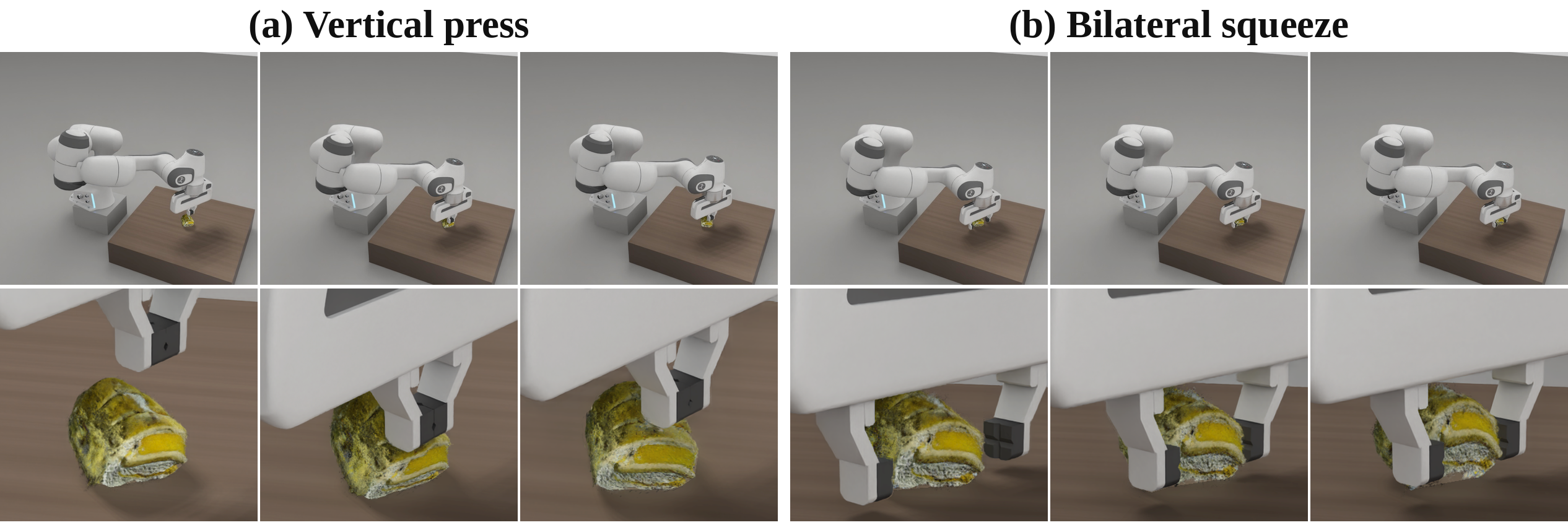}
\captionof{figure}{\textbf{Reusing Split Roll in Isaac Sim.} \mbox{Newton~MPM} simulates a vertical press (left) and a bilateral squeeze (right).}
\label{fig:robotasset}
\end{minipage}\par

\section{Conclusion and Future Work}
\label{sec:conclusion}

We presented MoSt-GS, a physics-based monocular reconstruction framework for jointly recovering the 3D motion and internal stress of deformable objects. By integrating progressively revealed geometry with differentiable dynamics, MoSt-GS jointly refines the initial material domain and the resulting motion. Independent visual and physical discretizations, coupled through shared deformation gradients, enable visually and physically consistent reconstruction without stress supervision. Furthermore, the reconstructed objects can serve as physically interactive digital twins, supporting novel robotic interactions without additional fitting. Future work will extend MoSt-GS to real-world scenarios with uncertain material properties and explore how reconstructed physical states can facilitate interaction-aware robot learning and manipulation.

\par
\setlength{\parskip}{6pt}
\onecolumn
\begingroup
\setlength{\multicolsep}{0pt}
\begin{multicols}{2}
\raggedcolumns
\raggedright
\interlinepenalty=10000
\urlstyle{same}

\input{main.bbl}
\end{multicols}
\endgroup
\end{document}

%% file: most-tables.tex
\usepackage{colortbl}
\definecolor{MSblue}{HTML}{E8F2F9}
\definecolor{MSwarm}{HTML}{FDF0E1}
\definecolor{MSviolet}{HTML}{F0EDF8}
\newcolumntype{L}[1]{W{l}{\dimexpr#1\linewidth-2\tabcolsep\relax}}
\newcolumntype{C}[1]{W{c}{\dimexpr#1\linewidth-2\tabcolsep\relax}}
\newcolumntype{B}[1]{>{\columncolor{MSblue}}C{#1}}
\newcommand{\MSgrid}[3]{%
  \fontsize{#1}{#2}\selectfont
  \setlength{\tabcolsep}{#3pt}%
  \renewcommand{\arraystretch}{1}%
  \setlength{\heavyrulewidth}{.72pt}%
  \setlength{\lightrulewidth}{.39pt}%
  \setlength{\cmidrulewidth}{.34pt}%
  \setlength{\cmidrulekern}{3pt}%
  \setlength{\aboverulesep}{1.0pt}%
  \setlength{\belowrulesep}{1.15pt}%
}
\newcommand{\MSdivider}{\specialrule{.3pt}{.6pt}{.6pt}}
\newcommand{\MSband}[1]{\rowcolor{#1}}
\newcommand{\MSth}[1]{{\bfseries #1}}